\documentclass{article}
\usepackage{microtype}
\usepackage{graphicx}
\usepackage{booktabs}
\usepackage{amsmath,amssymb}
\usepackage[normalem]{ulem}
\usepackage{array}
\usepackage{tabularx}
\usepackage{colortbl}
\usepackage{enumitem}
\usepackage{xspace}
\usepackage{tikz}
\usetikzlibrary{arrows.meta}
\usepackage{algorithm}
\usepackage[hyperfootnotes=false]{hyperref}

\usepackage{mlsys2025}
\usepackage{comment}
\renewcommand{\icmlruler}[1]{}
\AtBeginDocument{\setlength{\footskip}{24pt}}
\makeatletter
\newcommand{\printConferenceNotice}{%
  {\let\thefootnote\relax
   \footnotetext{\hspace*{-\footnotesep}\Notice@String}}}
\makeatother
\providecommand{\Description}[2][]{}
\hypersetup{pdfsubject={MLSys 2027 submission}}

\newcommand{\sys}{\textsc{Urgency}\xspace}
\newcommand{\fcfs}{\textsc{Fcfs}\xspace}
\newcommand{\edf}{\textsc{Edf}\xspace}
\newcommand{\sjf}{\textsc{Sjf}\xspace}
\newcommand{\edfp}{\textsc{Edf-p}\xspace}   
\newcommand{\sjfp}{\textsc{Sjf-p}\xspace}   

\newcommand{\gzero}{\gamma_0}          
\newcommand{\gpre}{\gamma_p}           
\newcommand{\gdec}{\gamma_d}           
\newcommand{\Lhat}{\widehat{L}}        
\newcommand{\ndec}{n_{\mathrm{dec}}}   
\newcommand{\msunit}{\,\mathrm{ms}}
\newcommand{\usunit}{\,\mu\mathrm{s}}
\newcommand{\reqs}{\,\mathrm{req/s}}

\mlsystitlerunning{Urgency: Slack-Based Request Scheduling for LLM Serving with Heterogeneous Latency SLOs}

\hypersetup{pdfauthor={Haoyu Gong, Zhaokang Ke, David Du}}
\begin{document}
\twocolumn[
\mlsystitle{\sys: Slack-Based Request Scheduling for LLM Serving
  with Heterogeneous Latency SLOs}
\begin{center}
\begin{tabular}{ccc}
\textbf{Haoyu Gong} & \textbf{Zhaokang Ke} & \textbf{David Du} \\
\texttt{gong0098@umn.edu} & \texttt{ke000030@umn.edu} & \texttt{du@umn.edu} \\
\multicolumn{3}{c}{University of Minnesota, Minneapolis, Minnesota, USA}
\end{tabular}
\end{center}
\vskip 0.3in
\begin{abstract}
LLM systems support services with heterogeneous service-level
objectives (SLOs) for either or both time-to-first-token (TTFT) and
end-to-end latency (E2E).
For examples, document summarization often requires prompt processing
to complete quickly (i.e., TTFT), while tool-using agents can be sensitive to the
completion latency of each tool invocation (i.e., E2E).
Existing schedulers typically rank waiting requests by either arrival order (\fcfs{}), deadline (\edf{}), or job size (\sjf{}),
therefore, cannot directly address heterogeneous
TTFT and E2E SLOs. We proposed and developed \sys{}, a scheduler that prioritizes
requests with the smallest \emph{slack}s: the remaining SLO time margin
after accounting the predicted remaining processing time.
We prioritize requests whose SLOs can still benefit from expedited
service and also proposed a bounded aging scheme for the requests missed
SLOs to prevent starvation. In addition, \sys{} uses an
E2E-aware proactive preemption to reclaim capacity for urgent requests.
To effectively compute slacks, we developed a lightweight closed-form predictor to
efficiently estimate  the remaining prefill or/and decode processing time
based on the visible states to the predictor.
The predictor achieves within
$9\%$ median error across all measured configurations and loads. We implement \sys{} in vLLM and compare it with
\fcfs{}, \edf{}, \edfp{}, \sjf{}, and \sjfp{}
on mixed-service workloads.
Our evaluation shows that \sys{} improves average TTFT SLO
attainment by up to $12$ percentage points over the best baseline
and reduces average p99 E2E violation time by
$76.6$--$100\%$ compared with \sjf{} and \sjfp{}.
\end{abstract}

]
\thispagestyle{plain}

\section{Introduction}
\label{sec:intro}

Large language models (LLMs) now serve a large and growing variety of
requests~\cite{alizadeh2024llm,dao2022flashattention,kwon2023efficient,
miao2024spotserve,patel2024splitwise,stojkovic2025dynamollm,
yu2022orca,zhou2022pets,peng2023study,invgate_chatgpt_stats_2025}
across diverse applications including conversational
assistants~\cite{chatgpt}, document
summarization~\cite{langchain_summarization}, coding
assistants~\cite{githubcopilot,liu2026agentic}, and agents that invoke
external tools~\cite{luo2025autellix,li2024personal}.
LLM serving systems, typically deployed on shared cloud
infrastructure~\cite{kwon2023efficient,zheng2024sglang,shetty2024building,yu2024monitorassistant}, must deliver
online responses under latency-related service-level objectives (SLOs).
A request executes in two stages: \emph{prefill} processes the input
prompt, while \emph{decode} generates output tokens autoregressively
until the output is completely generated. Latency therefore matters when a
response begins, when it finishes, or both, as captured by time-to-first-token
(TTFT) and end-to-end latency (E2E), respectively.

TTFT and E2E requirements vary independently across applications
(Table~\ref{tab:slo-types}). Summarization~\cite{cohan2018discourse}
combines long prompts with short, reading-paced outputs, motivating
tight TTFT but loose E2E SLOs. Coding
assistants~\cite{hendrycks2021measuring,githubcopilot} typically have
more modest prompts but need long outputs well above reading speed,
tightening E2E SLOs. Chatbots~\cite{chatgpt} can tolerate more relaxed
constraints on both, whereas tool-using agents~\cite{li2024personal,yao2023tree}
need fast initiation and completion because each result can block
subsequent steps. Requirements also vary within an application class
with reading speeds and downstream deadlines, and published targets
span orders of magnitude~\cite{liu2024andes,zhang2026jitserve,zhong2024distserve};
neither objective alone captures the needs of services sharing an engine.
Latency-based SLOs, therefore, are inherently
heterogeneous: requests from different services can carry very
different TTFT and E2E requirements
~\cite{zhong2024distserve,liu2024andes,chen2025slos,zhang2026jitserve}.

\begin{table}[t]
\centering
\small
\setlength{\tabcolsep}{4pt}
\caption{Representative TTFT and E2E SLOs
(cf.~\cite{chen2025slos,zhong2024distserve,zhang2026jitserve,liu2024andes};
SLO classes: \S\ref{sec:policy-slo}).}
\label{tab:slo-types}
\begin{tabular}{@{}
  >{\raggedright\arraybackslash}p{0.24\columnwidth}
  >{\raggedright\arraybackslash}p{0.315\columnwidth}
  >{\raggedright\arraybackslash}p{0.315\columnwidth}@{}}
\toprule
Application & TTFT SLO & E2E SLO \\
\midrule
Summarization &
  \textbf{Tight}---long prompts make prompt-processing delay dominant &
  \textbf{Loose}---the short summary is consumed at reading speed \\
\addlinespace[2pt]
Coder &
  \textbf{Moderate}---prompt latency is less critical &
  \textbf{Tight}---long completions must be generated quickly \\
\addlinespace[2pt]
Chatbot &
  \textbf{Loose}---a moderate first-token delay is acceptable &
  \textbf{Loose}---replies are consumed at reading speed \\
\addlinespace[2pt]
LLM with tools &
  \textbf{Tight}---tool interactions require fast response initiation &
  \textbf{Tight}---multi-step tool-call loops block on completion \\
\bottomrule
\end{tabular}
\end{table}

Existing scheduling policies are not designed for this setting.
Production inference engines such as vLLM~\cite{kwon2023efficient} and
SGLang~\cite{zheng2024sglang} typically admit waiting requests in
arrival order (first-come-first-served, \fcfs{}). Classical
deadline-aware scheduling prioritizes the earliest deadline
(\edf{}~\cite{liu1973scheduling}), while recent LLM schedulers also
consider predicted job size (including both prompt and output size), as in shortest-job-first
(\sjf{}~\cite{fu2024efficient,zheng2023response}).

Heterogeneous TTFT and E2E SLOs expose four limitations of these
policies. \textbf{L1: Existing request rankings for scheduling
capture only part of urgency.} \fcfs{} uses arrival order,
\edf{} uses SLO timing, and \sjf{} uses predicted size of work. None 
considers the following two jointly: how much time remains under the SLO and how much reminaing processing time
the request needs. \textbf{L2: The same delay has different
consequences under heterogeneous SLOs.} Request size alone does not
indicate delay tolerance. A larger request with a tight remaining SLO
margin may need earlier service than a smaller request with a loose
SLO. \textbf{L3: Existing request rankings do not distinguish savable from
un-savable requests.} Some requests can still meet an applicable SLO
if scheduled sooner, while others are predicted to miss all applicable
SLOs. Prioritizing the latter can further delay requests whose SLOs remain achievable.

\textbf{L4: Prioritizing waiting requests alone cannot reclaim occupied
capacity.} An urgent TTFT request may still miss its SLO while
decoding requests occupy the GPU. Passive preemption is triggered only by
resource pressure passively. (e.g., insufficient key-value cache capacity occurs).
Proactive preemption can deliberately reclaim memory capacity for urgent
requests. This can help urgent TTFT requests, but unrestricted
preemption may cause the victim to miss its own E2E SLO.

We present \sys{}, a scheduler that addresses L1--L2 through
\emph{slack-based prioritization}. Slack is the remaining SLO time
margin after accounting the predicted remaining processing time.
For TTFT, this processing time extends to the first token being generated. For E2E, it
extends to the request completion time. A smaller slack means less room to
wait. \sys{} ranks savable waiting requests by increasing slacks,
using the next  urgent SLO of each request that can still meet. Unlike \edf{},
which only considers when the timing of targeted SLO occurs, \sys{} also accounts
for the remaining processing time to meet SLO. Slacks thus provide a common
urgency measure across requests with different sizes and SLOs.

To address L3, \sys{} classifies a request as \emph{savable} if at
least one applicable SLO remains achievable, and \emph{un-savable} if
it is predicted to miss all SLOs. We prioritize savable
requests and defer un-savable ones, while a bounded aging mechanism eventually
promotes deferred \emph{un-savable} requests to prevent long delay or starvation. 
To address L4,
\sys{} uses \emph{E2E-aware proactive preemption} to reclaim capacity
for urgent TTFT requests. It considers the victim's predicted E2E
impact to avoid creating new SLO misses.

Slack computation, salvability classification, and preemption decisions
require estimates of remaining processing time in a efficient and effective
manner. Chunked-prefill
engines process prefill and decode work together
~\cite{agrawal2023sarathi,agrawal2024taming}, so processing time depends
on both a request's own work and the work scheduled from other requests alongside it.
Simple per-request based estimation is insufficient.

We develop a lightweight closed-form predictor  that
models processing time from the prefill and decode work being
executed from the current batch of requests. Combining this model with this particular request information and
scheduler-visible state yield the estimation of the remaining execution-time  in
$O(1)$ per request. Across all measured configurations and loads, the
median prediction error remains within $9\%$.

\noindent This paper makes the following contributions:
\begin{itemize}[
  leftmargin=1.2em,
  itemsep=8pt plus 0pt minus 0pt,
  parsep=0pt,
  topsep=3pt plus 0pt minus 0pt,
  partopsep=0pt
]
  \item \sys{}, a slack-based scheduler for heterogeneous TTFT
and E2E SLOs that prioritizes requests with achievable deadlines,
prevents starvation through bounded aging, and supports
E2E-aware proactive preemption (\S\ref{sec:policy}).

\item A lightweight, closed-form execution-time predictor
that enables $O(1)$ online slack computation using
scheduler-visible state, with median prediction error
within $9\%$ (\S\ref{sec:prediction}).

  \item An implementation of five scheduling policies
(\edf{}, \sjf{}, \edfp{}, \sjfp{}, and \sys{})
in vLLM, enabling a controlled evaluation against its default \fcfs{}
scheduler under the same engine configuration
(\S\ref{sec:eval}). \sys{} improves average TTFT SLO
attainment by up to $12$ percentage points over the best baseline
and reduces average p99 E2E violation time by
$76.6$--$100\%$ compared with \sjf{} and \sjfp{}.
\end{itemize}

The rest of the paper presents background (\S\ref{sec:background}),
the scheduler
(\S\ref{sec:policy}), and the predictor (\S\ref{sec:prediction}).
We then present the evaluation (\S\ref{sec:eval}), discuss related work
(\S\ref{sec:related}), and conclude (\S\ref{sec:conclusion}).

\section{Background}
\label{sec:background}

\subsection{LLM Inference and Its Latency Metrics}
\label{sec:bg-metrics}

An LLM request consists of a \emph{prompt} of $P$ input tokens
followed by $L$ output tokens generated auto-regressively, and it is
served in two phases,  \emph{prefill} and \emph{decode}, with opposite characteristics of hardware requirements. The
\emph{prefill} phase processes the prompt to populate the key/value
(KV) cache and produce the first output token. It is compute-bound,
and its cost scales with $P$. The \emph{decode} phase then emits one
token per forward pass/step, each pass attending to the request's growing
KV cache. It is memory-bound and its per-step cost is
largely independent of how many tokens remain to be generated but closely related to the prompt size plus the number of output tokens already generated.

A response/output is experienced at two moments---when it \emph{starts} and
when it \emph{completes}---and three standard metrics describe them.
\textbf{TTFT} (time to first token time) runs from arrival to the first
output token generated (i.e., queuing delay plus prefill execution time). \textbf{E2E}
(end-to-end latency) runs from arrival to the time generates the final output token.
\textbf{TPOT} (time per output token) is the averaged decode time per
output token,
$(\text{E2E}-\text{TTFT})/(L-1)$~\cite{zhong2024distserve}---the
\emph{pace} of delivery output tokens. Because
$\text{E2E} = \text{TTFT} + (L{-}1)\cdot\text{TPOT}$ by definition,
over a given output length requiring a delivery pace and requiring
timely completion are the same requirement. TPOT therefore plays one implicit
role in this study. The objectives of latency SLO constrains, and the
ones we schedule for, are TTFT and E2E. 

\subsection{Continuous Batching and Chunked Prefill}
\label{sec:bg-batching}

\emph{Continuous batching}~\cite{yu2022orca} keeps the GPU utilized by
allowing requests to join and leave the running batch (the
\emph{running queue}) at each \emph{engine step}, a fused forward pass
over scheduled tokens. Between steps, a \emph{scheduling pass} selects
requests for the next step. \emph{Chunked
prefill}~\cite{agrawal2023sarathi,agrawal2024taming} splits prompts into
chunks of at most $K$ tokens (the per-request chunk cap) and
co-schedules them with running requests' decode tokens.

Each step uses three bounded resources: \emph{sequence slots}, which
limit the running-request count; \emph{KV-cache blocks}, fixed-size
memory allocation units~\cite{kwon2023efficient}; and a per-step
\emph{token budget}. Requests hold slots and blocks until completion
or preemption. 
Under memory pressure, the engine can \emph{preempt} a running request,
freeing its KV blocks and returning it to the \emph{waiting queue}.
On resumption, it re-prefills the prompt plus previously generated
tokens (\emph{recomputation}).

\emph{Admission} moves a waiting request into the running queue for
prefill, controlling the queueing delay that dominates TTFT and largely
determining E2E completion time. Admission order alone, however, does
not determine completion: running decode requests share a pace of one
output token per step regardless of queue position. Step cost depends
on the number and phase mix of running requests---the step's token
composition. Execution-time prediction must therefore account for the
prefill and decode work a request shares steps with
(\S\ref{sec:prediction}).

\subsection{Predicting Output Length}
\label{sec:bg-lenpred}
 
A request's decode cost and  any prediction of its total
execution time depends on an accurate estimation of its output length $L$ which is  unknown at
admission time. Prior work shows $L$
can be usefully predicted at low cost---by lightweight learned
predictors~\cite{jin2023s,qiu2024power}, by an instruction-tuned
LLM perceiving its own response length~\cite{zheng2023response}, or
by refining imprecise estimates as generation
proceeds~\cite{zhang2026jitserve}. These estimates already serve
as scheduling inputs in deployed
schemes~\cite{iliakopoulou2025chameleon}. We therefore assume a
per-request estimate $\Lhat$ and use it as a plug-able input,
without assuming it is 100\% accurate, but with a declared  upper bound L on \texttt{max\_tokens}. The accuracy of this estimation is an explicit sensitivity axis of the
evaluation (\S\ref{sec:eval-sensitivity}), and prior measurements
indicate that a moderate accuracy suffices for
scheduling~\cite{iliakopoulou2025chameleon}.

\section{The \sys{} Policy}
\label{sec:policy}

\sys{} schedules requests by \emph{slack}: the margin between a
TTFT or E2E deadline and the predicted time to meet it. Admission
prioritizes requests with little remaining slack; optional proactive
preemption releases resources for an urgent first token when the
interruption is predicted to cause no new deadline miss.
Table~\ref{tab:notation} defines the notation.

\begin{table}[ht]
\centering
\small
\caption{Request, scheduler-state, and policy-parameter notation.}
\label{tab:notation}
\begin{tabularx}{\linewidth}{@{}l>{\raggedright\arraybackslash}X@{}}
\toprule
$t_{\mathrm{arr}}(r)$ & arrival time of request $r$ \\
$P_r$ & prompt length (tokens) \\
$\Lhat_r$ & predicted output length (\S\ref{sec:bg-lenpred}) \\
$g_r$ & output tokens already delivered \\
$M_r$, $\Theta_r$ & SLO class: TTFT latency multiplier; target TPOT \\
\midrule
$R(P)$ & low-load first-token execution time \\
$D_{\mathrm{TTFT}}$, $D_{\mathrm{E2E}}$ & TTFT / E2E deadlines,
  Eqs.~\eqref{eq:ddl-ttft}--\eqref{eq:ddl-e2e} \\
\midrule
$t$ & time of the current scheduling pass \\
$\ndec$ & \# of running decode-phase requests \\
$K$ & per-request prefill chunk cap (\S\ref{sec:bg-batching}) \\
$\widehat{T}_{\mathrm{pre}}$, $\widehat{T}_{\mathrm{dec}}$ & prefill / decode
  execution-time predictors (\S\ref{sec:prediction}) \\
$\tau_{\mathrm{pre}}$, $\tau_{\mathrm{E2E}}$ & predicted first-token /
  finish time \\
$s_{\mathrm{TTFT}}$, $s_{\mathrm{E2E}}$ & deadline slacks, $D - \tau$ \\
\midrule
$A$ & background aging window (\S\ref{sec:policy-admission}) \\
$\varepsilon$ & preemption trigger band (\S\ref{sec:policy-rescue}) \\
$\delta$ & victim post-preemption slack guard, $\delta > \varepsilon$ \\
\bottomrule
\end{tabularx}
\end{table}

\subsection{Policy Overview}
\label{sec:policy-overview}

\begin{figure}[t]
\centering
\resizebox{0.96\columnwidth}{!}{\definecolor{slkcol}{RGB}{65,105,87}%
\definecolor{lostcol}{HTML}{914D69}%
\definecolor{admcol}{HTML}{315C82}%
\definecolor{admborder}{HTML}{4A84BA}%
\definecolor{preborder}{HTML}{C76C91}%
\definecolor{frontborder}{HTML}{8895C7}%
\definecolor{scoreborder}{HTML}{5F9E78}%
\definecolor{backborder}{HTML}{C69A43}%
\definecolor{admbg}{HTML}{E5F2FF}%
\definecolor{prebg}{HTML}{FFE8EF}%
\definecolor{frontbg}{HTML}{EDF1FF}%
\definecolor{scorebg}{HTML}{E7F6EB}%
\definecolor{backbg}{HTML}{FFF3D8}%
\definecolor{prefillbg}{HTML}{FFFFFF}%
\definecolor{decodebg}{HTML}{FFF0F4}%
\tikzset{
  pf/.style={fill=black!65, draw=none},
  dc/.style={fill=black!32, draw=none},
  rc/.style={draw=black!65, dash pattern=on 1.6pt off 1.2pt,
             line width=0.5pt, fill=none},
  ddl/.style={line width=0.8pt, color=black},
  ddllost/.style={line width=0.8pt, color=lostcol},
  slk/.style={{Bar[width=3pt]}-{Bar[width=3pt]}, line width=0.7pt,
              color=slkcol},
  evict/.style={-{Stealth[length=2mm]}, line width=0.7pt, color=lostcol,
                rounded corners=3pt},
  admit/.style={-{Stealth[length=2mm]}, line width=0.7pt, color=admcol,
                rounded corners=3pt},
  move/.style={-{Stealth[length=2mm]}, line width=0.7pt, color=black!70},
  outerbox/.style={line width=1.0pt, rounded corners=2pt},
  lanebox/.style={draw=black!60, line width=0.5pt, rounded corners=1.5pt},
  hdr/.style={font=\tiny\bfseries, color=black!85, inner sep=1pt},
  boxtitle/.style={font=\scriptsize, inner sep=1.5pt},
  tl/.style={font=\tiny},
  rl/.style={font=\scriptsize\itshape},
}%
\begin{tikzpicture}[x=1cm, y=1cm, font=\scriptsize, line width=0.5pt]
  \fill[admbg, rounded corners=2pt] (-1.75,0.30) rectangle (5.75,-5.90);
  \fill[frontbg, rounded corners=1.5pt] (-0.65,-0.08) rectangle (5.20,-0.60);
  \fill[scorebg, rounded corners=1.5pt] (-0.65,-1.00) rectangle (5.20,-3.72);
  \fill[backbg, rounded corners=1.5pt] (-0.65,-4.12) rectangle (5.20,-5.70);
  \begin{scope}[yshift=-0.25cm]
    \fill[prebg, rounded corners=2pt] (-1.75,-6.38) rectangle (5.75,-10.68);
    \fill[prefillbg, rounded corners=1.5pt] (-0.65,-6.82) rectangle (5.20,-7.50);
    \fill[decodebg, rounded corners=1.5pt] (-0.65,-7.85) rectangle (5.20,-10.48);
  \end{scope}
  \draw[-{Stealth[length=1.8mm]}, black!70] (0,0.55) -- (4.9,0.55);
  \node[tl, black!70, anchor=south east] at (4.85, 0.57) {time};
  \node[tl, anchor=south west] at (0.04, 0.57) {now ($t$)};
  \draw[dash pattern=on 1.8pt off 1.4pt, black!40] (0,0.55) -- (0,-10.93);
  \draw[outerbox, draw=admborder] (-1.75, 0.30) rectangle (5.75, -5.90);
  \node[boxtitle, fill=admbg] at (2.00, 0.12)
      {\textbf{Admission} --- waiting queue, drained top to bottom};
  \draw[lanebox, draw=frontborder] (-0.65,-0.08) rectangle (5.20,-0.60);
  \node[hdr, fill=frontbg, anchor=west] at (-0.55,-0.34) {front (aged, FIFO)};
  \node[tl, color=black!70, anchor=west] at (1.90,-0.34) {(empty)};
  \draw[lanebox, draw=scoreborder] (-0.65,-1.00) rectangle (5.20,-3.72);
  \node[hdr, fill=scorebg, anchor=west] at (-0.55,-1.20)
      {scored (ranked by $\mathrm{score}(r,t)$, least first)};
  \node[rl, anchor=east] at (-0.12,-1.78) {a};
  \fill[pf] (0,-1.88) rectangle (2.5,-1.68);
  \draw[slk] (2.5,-1.78) -- (2.9,-1.78);
  \node[tl, color=slkcol, anchor=north] at (2.7,-1.94) {$s_{\mathrm{TTFT}}$};
  \draw[ddl] (2.9,-1.93) -- (2.9,-1.63);
  \node[tl, anchor=south] at (2.9,-1.61) {$D_{\mathrm{TTFT}}$};
  \node[rl, anchor=east] at (-0.12,-2.50) {c};
  \fill[pf] (0,-2.60) rectangle (1.5,-2.40);
  \fill[dc] (1.5,-2.60) rectangle (3.8,-2.40);
  \draw[ddllost] (1.0,-2.65) -- (1.0,-2.35);
  \node[tl, color=lostcol, anchor=south] at (1.0,-2.33) {$D_{\mathrm{TTFT}}$};
  \draw[slk] (3.8,-2.50) -- (4.6,-2.50);
  \node[tl, color=slkcol, anchor=south] at (3.95,-2.34) {$s_{\mathrm{E2E}}$};
  \draw[ddl] (4.6,-2.65) -- (4.6,-2.35);
  \node[tl, anchor=south] at (4.6,-2.33) {$D_{\mathrm{E2E}}$};
  \node[rl, anchor=east] at (-0.12,-3.22) {b};
  \fill[pf] (0,-3.32) rectangle (1.1,-3.12);
  \draw[slk] (1.1,-3.22) -- (4.2,-3.22);
  \node[tl, color=slkcol, anchor=north] at (2.0,-3.38) {$s_{\mathrm{TTFT}}$};
  \draw[ddl] (4.2,-3.37) -- (4.2,-3.07);
  \node[tl, anchor=south] at (4.2,-3.05) {$D_{\mathrm{TTFT}}$};
  \draw[move] (4.90,-3.72) -- (4.90,-4.12);
  \node[tl, color=black!70, anchor=east] at (4.80,-3.92) {demote};
  \draw[lanebox, draw=backborder] (-0.65,-4.12) rectangle (5.20,-5.70);
  \node[hdr, fill=backbg, anchor=west] at (-0.55,-4.32)
      {background (overdue, FIFO)};
  \node[rl, anchor=east] at (-0.12,-4.98) {d};
  \fill[pf] (0,-5.08) rectangle (1.3,-4.88);
  \fill[dc] (1.3,-5.08) rectangle (4.7,-4.88);
  \draw[ddllost] (0.9,-5.13) -- (0.9,-4.83);
  \node[tl, color=lostcol, anchor=south] at (0.9,-4.81) {$D_{\mathrm{TTFT}}$};
  \draw[ddllost] (4.45,-5.13) -- (4.45,-4.83);
  \node[tl, color=lostcol, anchor=south] at (4.45,-4.81) {$D_{\mathrm{E2E}}$};
  \node[tl, color=lostcol, anchor=north] at (2.6,-5.16) {no live deadline};
  \draw[move] (-0.65,-5.30) .. controls (-1.50,-4.85) and (-1.50,-0.79)
      .. (-0.65,-0.34);
  \node[tl, color=black!70, rotate=90] at (-1.48,-2.82)
      {promote (after window $A$)};
  \draw[admit] (0.35,-5.90) -- (0.35,-6.63);
  \node[tl, color=admcol, anchor=west] at (0.47,-6.265) {admit};
  \node[tl, anchor=west, align=left, inner sep=1pt] at (1.35,-6.265)
      {if $a$ is critical ($s_{\mathrm{TTFT}} \le \varepsilon$)\\
       and lacks budget, preempt first:};
  \begin{scope}[yshift=-0.25cm]
  \draw[outerbox, draw=preborder] (-1.75,-6.38) rectangle (5.75,-10.68);
  \node[boxtitle, fill=prebg] at (2.00,-6.56)
      {\textbf{Preemption} --- running queue};
  \draw[lanebox, draw=preborder] (-0.65,-6.82) rectangle (5.20,-7.50);
  \node[hdr, fill=prefillbg, anchor=west] at (-0.55,-7.00) {prefill phase (never a victim)};
  \node[rl, anchor=east] at (-0.12,-7.28) {e};
  \fill[pf] (0,-7.38) rectangle (1.8,-7.18);
  \fill[dc] (1.8,-7.38) rectangle (3.7,-7.18);
  \draw[lanebox, draw=preborder] (-0.65,-7.85) rectangle (5.20,-10.48);
  \node[hdr, fill=decodebg, anchor=west] at (-0.55,-8.05) {decode phase (victim candidates)};
  \node[rl, anchor=east] at (-0.12,-8.65) {f};
  \fill[dc] (0,-8.75) rectangle (1.4,-8.55);
  \draw[ddllost] (0.95,-8.80) -- (0.95,-8.50);
  \node[tl, color=lostcol, anchor=south] at (0.95,-8.48) {$D_{\mathrm{E2E}}$};
  \node[tl, color=lostcol, anchor=west] at (1.70,-8.65)
      {overdue: no deadline to protect};
  \node[rl, anchor=east] at (-0.12,-9.32) {g};
  \draw[rc] (0,-9.42) rectangle (1.1,-9.22);
  \fill[dc] (1.1,-9.42) rectangle (2.15,-9.22);
  \draw[slk] (2.15,-9.32) -- (3.6,-9.32);
  \draw[ddl] (3.6,-9.47) -- (3.6,-9.17);
  \node[tl, anchor=south] at (3.6,-9.15) {$D_{\mathrm{E2E}}$};
  \node[tl, color=lostcol, anchor=west] at (3.90,-9.32)
      {$\ge \delta$: evicted};
  \node[rl, anchor=east] at (-0.12,-9.99) {h};
  \draw[rc] (0,-10.09) rectangle (1.15,-9.89);
  \fill[dc] (1.15,-10.09) rectangle (2.25,-9.89);
  \draw[slk] (2.25,-9.99) -- (2.65,-9.99);
  \draw[ddl] (2.65,-10.14) -- (2.65,-9.84);
  \node[tl, anchor=south] at (2.65,-9.82) {$D_{\mathrm{E2E}}$};
  \node[tl, anchor=west] at (2.95,-9.99) {$< \delta$: kept};
  \end{scope}
  \draw[evict] (5.20,-8.90) -- (6.05,-8.90) -- (6.05,-5.45)
      -- (5.20,-5.45);
  \node[tl, color=lostcol, rotate=90] at (6.18,-7.175) {preempt};
  \draw[evict] (5.20,-9.57) -- (6.40,-9.57) -- (6.40,-3.55)
      -- (5.20,-3.55);
  \node[tl, color=lostcol, rotate=90] at (6.53,-6.525) {preempt};
  \begin{scope}[yshift=-0.25cm]
  \fill[pf] (-0.65,-11.00) rectangle (-0.39,-10.90);
  \node[tl, anchor=west] at (-0.35,-10.95) {predicted prefill};
  \fill[dc] (1.45,-11.00) rectangle (1.71,-10.90);
  \node[tl, anchor=west] at (1.75,-10.95) {predicted decode};
  \draw[ddl] (3.55,-11.05) -- (3.55,-10.85);
  \node[tl, anchor=west] at (3.63,-10.95) {deadline};
  \draw[slk] (4.65,-10.95) -- (5.00,-10.95);
  \node[tl, anchor=west] at (5.06,-10.95) {slack (score)};
  \draw[ddllost] (-0.65,-11.38) -- (-0.65,-11.18);
  \node[tl, anchor=west] at (-0.57,-11.28) {lost deadline};
  \draw[rc] (0.95,-11.38) rectangle (1.35,-11.18);
  \node[tl, anchor=west] at (1.43,-11.28) {recomputation if evicted};
  \end{scope}
\end{tikzpicture}%
}
\caption{\sys{} scheduling decisions in one pass
(\S\ref{sec:policy-slo}--\S\ref{sec:policy-rescue}).}
\Description{Two stacked frames. The Admission frame contains the
three waiting-queue lanes as separate boxes: front (empty); scored,
with requests a, c, b shown as timelines with deadline flags and
slack intervals; and background, with overdue request d. A demote
arrow crosses the gap from the scored to the background lane, and a
promote arrow returns up the left side from background to front. An
admit arrow leads from the Admission frame to the Preemption frame
below, which shows the running queue split into a prefill-phase group
(request e, never a victim) and a decode-phase group (requests f, g,
h, the victim candidates); preempt arrows return overdue victim f to
the background lane and feasible victim g to the scored lane.}
\label{fig:policy}
\end{figure}
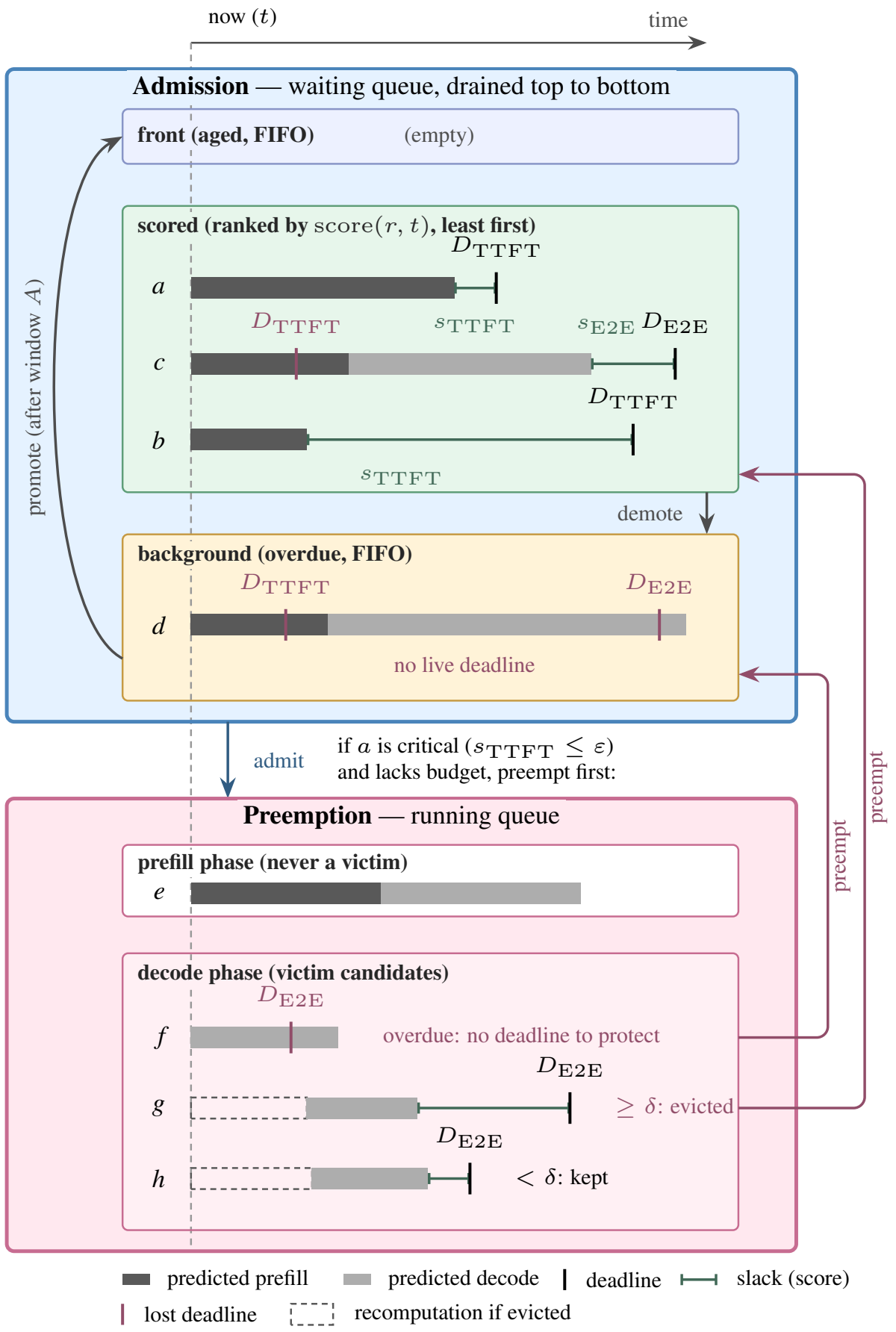

Before each engine step, \sys{} re-scores the waiting queue, optionally
preempts running requests, and admits waiting requests into the
available budget (Figure~\ref{fig:policy}). The waiting queue has three
lanes, served in strict priority order: \emph{front} for overdue
requests promoted after an aging window $A$, \emph{scored} for requests
with a live deadline, and \emph{background} for other overdue requests.
This ordering prioritizes savable work while bounding its deferral of
late requests. Running requests are in prefill or decode; preemption
is their only path back to the waiting queue.

\subsection{Per-Request Deadlines and Urgency Scoring}
\label{sec:policy-slo}
\label{sec:policy-key}

\paragraph{Deadlines.}
A request's SLO class specifies a TTFT latency multiplier $M_r$ and a
target TPOT $\Theta_r$ (\S\ref{sec:intro}). Let $R(P)$ be
the low-load first-token execution time for a $P$-token
prompt~\cite{chen2025slos,iliakopoulou2025chameleon}. At arrival,
request $r$ receives fixed deadlines
\begin{align}
D_{\mathrm{TTFT}}(r) &= t_{\mathrm{arr}}(r) + M_r \cdot R(P_r),
\label{eq:ddl-ttft}\\
D_{\mathrm{E2E}}(r) &= D_{\mathrm{TTFT}}(r) + (\Lhat_r{-}1)\cdot\Theta_r.
\label{eq:ddl-e2e}
\end{align}
The E2E deadline extends the TTFT deadline at the class's target TPOT
for the predicted output length $\Lhat_r$ (\S\ref{sec:bg-lenpred}).

\paragraph{Predicted completion times.}
At pass time $t$, the predictors in \S\ref{sec:prediction} use the
prefill chunk cap $K$ and $\ndec$, the number of decode-phase requests
currently in the running queue:
\begin{align}
\tau_{\mathrm{pre}}(r,t) &= t + \widehat{T}_{\mathrm{pre}}(P_r{+}g_r,\,\ndec,\,K),
\label{eq:tau-pre}\\
\tau_{\mathrm{E2E}}(r,t) &= \tau_{\mathrm{pre}}(r,t) \nonumber\\
&\quad +\widehat{T}_{\mathrm{dec}}(\Lhat_r{-}g_r{-}1,\,\ndec{+}1).
\label{eq:tau-e2e}
\end{align}
For a preempted request, $g_r>0$ tokens have already been delivered;
they must be recomputed along with the prompt before decoding resumes.
The slacks are $s_{\mathrm{TTFT}}=D_{\mathrm{TTFT}}-\tau_{\mathrm{pre}}$
and $s_{\mathrm{E2E}}=D_{\mathrm{E2E}}-\tau_{\mathrm{E2E}}$.
A deadline is \emph{live} when its slack is non-negative.

\paragraph{Urgency score.}
The scored lane uses the earliest live deadline, with smaller slack
first and arrival order breaking ties:
\begin{equation}
\label{eq:ladder}
\mathrm{score}(r,t)=
\begin{cases}
s_{\mathrm{TTFT}}(r,t) & g_r{=}0 \text{ and } s_{\mathrm{TTFT}}\geq0,\\
s_{\mathrm{E2E}}(r,t) & \text{else, if } s_{\mathrm{E2E}}\geq0,\\
\text{overdue} & \text{otherwise.}
\end{cases}
\end{equation}
A fresh request first competes on TTFT slack. Once TTFT is unmeetable,
it competes on E2E slack; a preempted request also uses E2E because its
first-token outcome is settled. With no live deadline, it leaves the
scored lane. Slack combines deadlines, remaining work, and current
load on a common scale across classes, and targets the objective
that remains achievable. In Figure~\ref{fig:policy}, E2E-ranked
$c$ therefore lies between TTFT-ranked $a$ and $b$.
Scores require one $O(1)$ predictor evaluation per waiting request per
pass and remain fixed within that pass.

\subsection{Queue Management and Admission}
\label{sec:policy-admission}
\label{sec:policy-overdue}

New arrivals and preempted requests enter the scored lane.
During re-scoring, requests with no live deadline are demoted to
the background lane, ordered by demotion time (FIFO).
Once their waiting time in this lane reaches $A$, they are promoted
to the front lane, ordered by promotion time (FIFO).
These transitions are one-way: lower load may restore a request's
predicted slack, but does not reverse its lane assignment.

Overdue requests are deferred rather than dropped: late responses
retain value, and dropping requests could improve attainment without
completing them~\cite{wang2024revisiting}.
Before promotion, these requests use only capacity left unused by
higher-priority lanes. Their deferral is bounded by $A$ plus the
front-lane wait.
Setting $A=0$ immediately promotes overdue requests, whereas
$A\to\infty$ can cause starvation
(\S\ref{sec:eval-sensitivity}).
If all waiting requests are promoted to the front lane, admission
follows FIFO order by promotion time.

Algorithm~\ref{alg:scheduling} summarizes each scheduling pass.
Admission uses the sequence slots, KV-cache blocks, and per-step
token budget remaining after scheduling running requests.
Each admitted request consumes one slot and the blocks and tokens
required for its next prefill chunk.
Rescue may free slots and blocks before admission.
Admission stops at the first request that cannot fit, preserving
queue priority.

\begin{algorithm}[t]
\caption{One \sys{} scheduling pass}
\label{alg:scheduling}
\small
\begin{tabularx}{\linewidth}{@{}r@{\hspace{0.6em}}>{\raggedright\arraybackslash}X@{}}
\multicolumn{2}{@{}p{\linewidth}@{}}{
\textbf{Queues:} front $F$, scored $S$, background $B$,
in priority order $F \to S \to B$.
Refresh the queue on dirty accesses.}\\[2pt]

1 & Fix $t$ and $\ndec$ for this pass;
    $V\gets\varnothing$.\\
2 & \textbf{if} rescue is enabled and the queue head meets
    the trigger conditions (\S\ref{sec:policy-rescue}) \textbf{then}\\
3 & \quad Plan victims for the head's entire remaining prefill.\\
4 & \quad \textbf{if} estimated capacity suffices \textbf{then}
    preempt and reset the victims; hold them in $V$ outside
    the waiting queue.\\
5 & \textbf{end if}\\
6 & Schedule running requests; update available resources.\\
7 & \textbf{if} admission is enabled and running-request scheduling
    caused no native preemption \textbf{then}\\
8 & \quad Admit in queue order with prefill chunks capped by
    remaining tokens; stop at the first blocked head.\\
9 & \textbf{end if}\\
10 & \textbf{if} $V\neq\varnothing$ \textbf{then}
     reinsert $V$ into $S$ and mark the queue dirty.\\
\end{tabularx}
\end{algorithm}

\subsection{Preemption}
\label{sec:policy-rescue}

Two kinds of preemption act on the running queue. 
\emph{Passive} preemption remains enabled under all policies:
when a running request cannot extend its KV allocation, the engine
preempts running work to keep the step feasible
(\S\ref{sec:bg-batching}).
\sys{} additionally supports opt-in \emph{proactive} preemption,
called \emph{deadline rescue}.
Rescue addresses a limitation of admission ordering: an urgent
prefill cannot start while running requests hold the required
resources. It reclaims slots and KV memory from decode-phase
requests to enable earlier admission. For victims not already
overdue, rescue checks that their E2E deadlines remain achievable
after interruption and recomputation under the predictor's
assumptions (\S\ref{sec:prediction}).

\paragraph{Trigger.}
Rescue is considered at most once per scheduling pass, before
running-request scheduling and admission. It requires
(1) an empty front lane and a waiting-queue head whose recomputed
score uses TTFT slack with $0 \leq s_{\mathrm{TTFT}} \leq \varepsilon$;
(2) no free sequence slot or insufficient KV-cache blocks for the
target's estimated next prefill chunk; and
(3) at least one eligible running decode-phase victim, as defined
below. The trigger does not check the token budget.

Preemption proceeds only if the victim plan is estimated to provide
a slot and enough KV-cache blocks for the target's entire remaining
prefill. These resources are not reserved, so same-pass admission
is not guaranteed.

\paragraph{Victim selection.}
Only running decode-phase requests that have never been preempted
are considered. A candidate is eligible if its current E2E slack
is negative or its predicted post-preemption E2E slack is at least
$\delta$, accounting for recomputation of all previously computed
tokens (Eqs.~\eqref{eq:tau-pre}--\eqref{eq:tau-e2e}).
Overdue candidates are selected first, followed by feasible
candidates in decreasing order of post-preemption slack.
Each pass plans at most one rescue for the eligible queue head.
Preemption proceeds only if estimated post-preemption capacity
covers a sequence slot and KV-cache blocks for the target's entire
remaining prefill, without assuming prefix-cache reuse; otherwise,
rescue is skipped.
Other requests may use remaining capacity through normal admission
or be considered for rescue in later passes if still eligible.
Requests whose TTFT slack becomes negative no longer qualify
(Eq.~\eqref{eq:ladder}).

\paragraph{Re-insertion and safeguards.}
Rescue victims retain delivered tokens and deadlines but release
their KV allocations (\S\ref{sec:bg-batching}).
They re-enter the scored lane after the base scheduling pass and
are reclassified at the next queue refresh.
Feasible victims rank by E2E slack, accounting for recomputation
and remaining decode; infeasible victims enter the background lane.
After readmission, the engine recomputes the prompt and previously
delivered tokens before resuming decoding.
Requests previously preempted by either mechanism are excluded
from proactive victim selection, although passive preemption
may affect them again.
For feasible victims, the guard requires at least $\delta$
predicted post-preemption E2E slack, with $\delta>\varepsilon$,
providing a margin for readmission delays and prediction error.
Victims cannot trigger rescue themselves because their first token
has already been delivered.
\S\ref{sec:eval-tradeoffs} compares rescue with \edfp{} and \sjfp{}.

\section{Predicting Execution Time}
\label{sec:prediction}

\sys{} predicts execution time if a request is admitted now,
excluding queueing delay, which depends on admission decisions.
We model each engine step's execution time from its token composition
and combine this model with prefill and decode step counts.
This yields the closed-form predictors
$\widehat{T}_{\mathrm{pre}}$ and $\widehat{T}_{\mathrm{dec}}$
for slack scoring and victim feasibility, and the low-load
reference $R(P)=\widehat{T}_{\mathrm{pre}}(P,0,K)$ for deadlines.
Each prediction costs $O(1)$ and uses only request lengths,
engine configuration, and scheduler-visible state.
Predictions assume uninterrupted execution after admission.

We profile vLLM with Llama-2-7B/13B on one A100-40GB using
ShareGPT~\cite{sharegpt2023} requests.
Profiling covers unchunked prefill and varying prefill chunk caps,
at offered rates of $0.3/0.6/0.9$ of each model's saturation
throughput.
The traces contain 1.3M steps and approximately 50K requests;
request-level analyses use completed, never-preempted requests.
Detailed profiling configurations are provided in the Appendix~\ref{sec:pred-setup-detail}.

\subsection{The Step-Time Model}
\label{sec:pred-steptime}

\begin{figure}[t]
  \centering
  \includegraphics[width=\columnwidth]{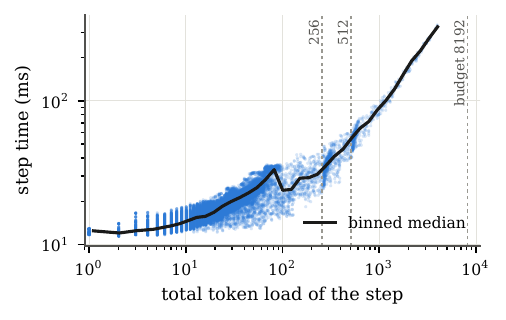}
  \caption{Step time by total token load (Llama-2-7B).}
  \label{fig:steptime}
\end{figure}

An engine step processes $\mathrm{pf}$ prefill tokens and $\mathrm{dc}$
decode tokens. Figure~\ref{fig:steptime} shows a fixed processing floor
followed by approximately linear growth with token load. Binned medians
at different offered loads follow the same curve: load changes the
work batched into each step, while the relationship between composition
and processing time remains similar. We model step time as
\begin{equation}
\label{eq:steptime}
\hat{t}(\mathrm{pf},\mathrm{dc})
=\gzero+\gpre\cdot\mathrm{pf}+\gdec\cdot\mathrm{dc},
\end{equation}
where $\gzero$ is the fixed per-step cost and $\gpre$, $\gdec$ are
incremental per-token costs. Separating token types captures their
different processing costs and roughly halves the error of a model
using total tokens alone~\cite{dai2025throughput}. 

For each LLM, we fit the three coefficients offline by least squares,
using each traced step's prefill and decode token counts and measured
execution time. We combine data from all profiled chunking
configurations and offered loads, yielding one set of coefficients
per LLM.
The fitted model achieves $R^2=0.976$ on both LLMs, with median
absolute percentage errors (MdAPE) of $5.4\%$ (7B) and $3.8\%$ (13B).
These coefficients are reused across configurations and loads:
the runtime predictors account for chunking through step counts
and token composition, without recalibrating the step-time model.
Coefficients are specific to the model, GPU, and engine configuration
and are re-profiled when the setup changes.
Appendix Table~\ref{tab:stepmodels} reports the calibrated coefficients
and step-time model comparisons.

\subsection{Prefill Prediction}
\label{sec:pred-prefill}

A request's \emph{prefill span} extends from the start of its first
prefill step to the end of the step emitting its first token.
In our profiling traces, completed, never-preempted requests occupy
$\lceil P/K\rceil$ consecutive steps under chunk cap $K$, with no
further chunk truncation by the per-step token budget.
Without a binding cap, prefill completes in one step.
We estimate co-batched decode work in each step using the current
number of running decode-phase requests, $\ndec$.
Summing Eq.~\eqref{eq:steptime} gives
\begin{equation}
\label{eq:prefill}
\begin{split}
&\widehat{T}_{\mathrm{pre}}(P,\ndec,K)\\
&\quad=\lceil P/K\rceil\cdot(\gzero+\gdec\,\ndec)+\gpre P.
\end{split}
\end{equation}
The model reuses the calibrated step-time coefficients without
additional fitting to prefill spans.
It omits other requests' co-admitted prefill tokens ($F_0$),
whose number depends on the admission decisions the predictor
informs.
Across the evaluated settings, its MdAPE ranges from
$6.5$ to $9.0\%$, within approximately two percentage points
of an oracle using realized step compositions.
Appendix Table~\ref{tab:spanmodels} compares prefill prediction errors
against alternative models and the oracle.

\subsection{Decode Prediction}
\label{sec:pred-decode}

Standard autoregressive decoding emits one token per request per step,
so an output of $L$ tokens requires $L-1$ decode steps after prefill.
We exclude speculative and other multi-token-per-step
decoding~\cite{leviathan2023fast,li2026adaserve}.
In our traces, average decode-step time varies with offered load
but is nearly independent of output length and chunking configuration.
For $n$ remaining decode steps at concurrency $d$, we apply
Eq.~\eqref{eq:steptime} with $\mathrm{pf}=0$:
\begin{equation}
\label{eq:decode}
\widehat{T}_{\mathrm{dec}}(n,d)=n\cdot(\gzero+\gdec\,d).
\end{equation}
For a waiting request, $n=\Lhat_r-g_r-1$ and $d=\ndec+1$,
including the request itself (Eq.~\eqref{eq:tau-e2e}).
The current concurrency thus approximates the future average.
The model reuses the step-time coefficients without additional
fitting or arrival-rate inputs.

Evaluated using each request's realized average decode concurrency,
the per-step estimate has $5$--$9\%$ median error across the three
profiled rates.
Omitting co-batched prefills underestimates mean step time by
$6$--$15\%$, with larger gaps at higher load.
Appendix~\ref{sec:pred-decode-detail} details decode validation and
the effect of omitted co-batched prefills.

\section{Evaluation}
\label{sec:eval}

We answer two questions. \textbf{Q1:} How does \sys{} compare with
deadline-blind, deadline-only, and size-based scheduling on TTFT and E2E
SLO attainment, violation severity, and scheduling cost
(\S\ref{sec:eval-perf})? \textbf{Q2:} How sensitive are these results to
output-length accuracy, service composition, SLO strictness, and the
policy parameters (\S\ref{sec:eval-sensitivity})?

\subsection{Experimental Setup}
\label{sec:eval-setup}

\paragraph{Testbed.}
We evaluate Llama-2-7B on a server with one NVIDIA A100 PCIe 40\,GB
GPU, two AMD EPYC 7763 64-core CPUs (128 cores total), and 256\,GB of
host memory. We use PyTorch 2.10.0 with CUDA 12.8 for our evaluation.

\paragraph{Workloads and Configuration.}
We construct mixed-service request streams from the datasets in
Table~\ref{tab:eval-workloads}, assigning each service its listed share
and SLO class. All policies replay the same requests and arrival times.

\paragraph{Baselines.}
\label{sec:policy-family}
We implement five scheduling policies---\edf{},
\sjf{}~\cite{zhang2026jitserve}, \edfp{}, \sjfp{},
and \sys{}---on top of vLLM (commit
\texttt{58f0e766}) and compare them against
vLLM's default \fcfs{} scheduler under the same engine configuration.
Table~\ref{tab:policy-family} summarizes the admission orderings.
\edf{} prioritizes TTFT deadlines before the first token and E2E
deadlines afterward. When admission is blocked, \edfp{} and \sjfp{}
preempt strictly worse-ranked running requests, worst first, using binding
deadlines and remaining size, respectively. Remaining size includes
unprocessed sequence tokens and undelivered predicted output.
\sys{} uses deadline rescue with
$A=10\,$s, $\varepsilon=0.5\,$s, and $\delta=1.0\,$s.
We also compare against state-of-the-art LLM serving systems 
Sarathi-Serve~\cite{agrawal2024taming} (commit
\texttt{96f99117}).

\begin{table}[t]
\centering
\small
\caption{Scheduling policies
(preemption: \S\ref{sec:policy-rescue}).}
\label{tab:policy-family}
\setlength{\tabcolsep}{4pt}
\begin{tabular}{@{}lll@{}}
\toprule
Policy & Ordering & Inputs beyond the request \\
\midrule
\fcfs{}  & arrival time & none \\
\sjf{}   & predicted size $P_r + \Lhat_r$ & $\Lhat$ \\
\edf{}   & binding deadline & deadlines (via $\Lhat$) \\
\sys{}   & least $\mathrm{score}(r,t)$ (Eq.~\ref{eq:ladder}) &
  deadlines, predictor \\
\bottomrule
\end{tabular}
\end{table}

\paragraph{Metrics.}
We report TTFT and E2E SLO attainment, E2E goodput (requests completed
within their E2E deadline per second), and p99 E2E violation
time~\cite{wang2024revisiting}. All request-level metrics include every
offered request. We also report per-service p99 queueing delay,
preemption victim counts, recomputed token counts, and mean per-step
scheduling overhead.

\begin{table*}[t]
\centering
\small
\setlength{\tabcolsep}{4pt}
\caption{Workload composition and SLO classes ($\Theta$ in ms).}
\label{tab:eval-workloads}
\begin{tabularx}{\textwidth}{@{}>{\raggedright\arraybackslash}p{0.19\textwidth}>{\raggedright\arraybackslash}p{0.23\textwidth}>{\raggedright\arraybackslash}Xrc@{}}
\toprule
Workload & Service & Dataset & Share (\%) & SLO Class $(M,\Theta)$ \\
\midrule
A: Freemium chat
  & chat-basic     & ShareGPT~\cite{sharegpt2023}   & 75 & $(6,250)$ \\
 & chat-premium   & ShareGPT   & 25 & $(4,150)$ \\
\addlinespace[2pt]
B: Summarization modes
  & summarize-batch       & LongBench~\cite{bai2024longbench} & 70 & $(6,150)$ \\
 & summarize-interactive & LongBench & 30 & $(2,250)$ \\
\addlinespace[2pt]
C: Assistant $+$ docs
  & chat-basic      & ShareGPT  & 33 & $(6,250)$ \\
 & chat-premium    & ShareGPT  & 33 & $(4,150)$ \\
 & summarize-batch & LongBench & 33 & $(6,150)$ \\
\addlinespace[2pt]
D: Assistant $+$ news
  & chat-basic   & ShareGPT & 33 & $(6,250)$ \\
 & chat-premium & ShareGPT & 33 & $(4,150)$ \\
 & news-batch   & CNN/DailyMail~\cite{nallapati2016abstractive} & 33 & $(6,150)$ \\
\bottomrule
\end{tabularx}
\end{table*}

\subsection{Overall Performance}
\label{sec:eval-perf}

\begin{figure*}[t]
\centering
\includegraphics[width=\textwidth]{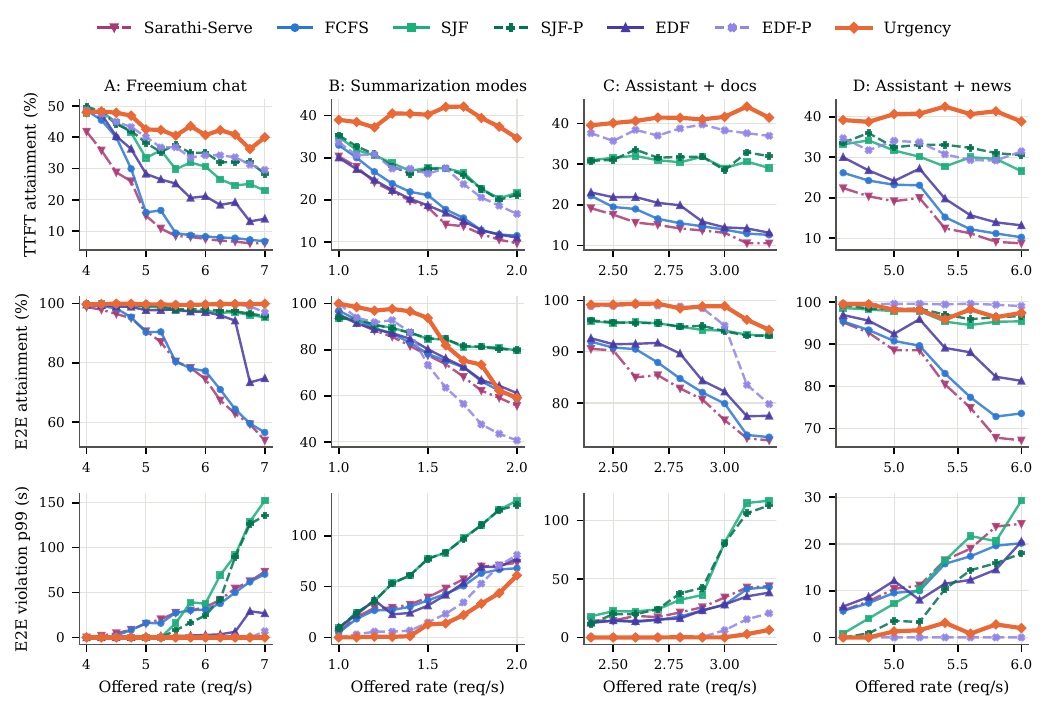}
\caption{TTFT and E2E attainment and p99 E2E violation time across offered rate.}
\Description{A four-column, three-row grid of line plots, one column per
workload A to D and one row per metric, with seven lines per panel, one
per baseline. In the top row Urgency's line is highest across
almost the whole rate range in every column. In the middle row Urgency
is highest in columns A and C, and near the top in B and D. In the
bottom row Urgency's line is flat and close to zero in columns A, C and
D, and lowest in column B, while SJF and FCFS rise steeply with rate.}
\label{fig:eval-gains}
\end{figure*}

We compare \sys{} against Sarathi-Serve and five
alternative scheduling policies across workloads A--D.
Figure~\ref{fig:eval-gains} presents performance across
offered rates, while Table~\ref{tab:eval-gains}
summarizes the average results for each workload.
Sarathi-Serve performs similarly to vLLM \fcfs{},
so we focus our analysis on the scheduling policies
evaluated within the same vLLM framework.

\begin{table*}[t]
\centering
\footnotesize
\setlength{\tabcolsep}{3.6pt}
\caption{Average TTFT and E2E SLO attainment (\%),
E2E goodput (req/s), and p99 E2E violation time (s)
across offered rates.}
\label{tab:eval-gains}
\begin{tabular}{@{}l rrrr rrrr rrrr rrrr@{}}
\toprule
& \multicolumn{4}{c}{A: Freemium chat}
& \multicolumn{4}{c}{B: Summarization modes}
& \multicolumn{4}{c}{C: Assistant $+$ docs}
& \multicolumn{4}{c}{D: Assistant $+$ news} \\
\cmidrule(lr){2-5}\cmidrule(lr){6-9}\cmidrule(lr){10-13}\cmidrule(lr){14-17}
Baseline
& TTFT & E2E & Good. & Viol.
& TTFT & E2E & Good. & Viol.
& TTFT & E2E & Good. & Viol.
& TTFT & E2E & Good. & Viol. \\
\midrule
Sarathi-Serve & 16.0 & 80.2 & 4.27 & 28.8 & 18.4 & 76.3 & 1.10 & 43.3 & 14.4 & 81.9 & 2.28 & 25.8 & 15.4 & 81.9 & 4.29 & 14.8 \\
\fcfs{}   & 19.5 & 81.6 & 4.35 & 27.0 & 20.5 & 78.4 & 1.14 & 39.5 & 16.3 & 83.9 & 2.33 & 23.1 & 18.2 & 84.5 & 4.44 & 13.2 \\
\sjf{}    & 34.1 & 98.0 & 5.38 & 41.2 & 27.2 & 86.1 & 1.28 & 73.9 & 30.7 & 94.7 & 2.65 & 52.0 & 30.4 & 96.6 & 5.11 & 13.8 \\
\sjfp{}   & 37.7 & 98.4 & 5.40 & 34.1 & 27.0 & 86.1 & 1.28 & 73.4 & 31.6 & 94.8 & 2.65 & 50.5 & 32.8 & 97.5 & 5.16 &  8.3 \\
\edf{}    & 27.7 & 94.1 & 5.12 &  5.7 & 19.1 & 79.0 & 1.15 & 41.7 & 18.3 & 86.5 & 2.41 & 21.9 & 21.3 & 90.2 & 4.75 & 11.8 \\
\edfp{}   & 38.1 & 99.5 & 5.47 &  0.5 & 25.7 & 71.9 & 1.01 & 27.1 & 37.8 & 94.6 & 2.64 &  4.8 & 31.9 & 99.4 & 5.27 &  0.0 \\
\sys{}    & \textbf{43.1} & \textbf{99.8} & \textbf{5.49} &  \textbf{0.0} & \textbf{39.2} & 85.1 & 1.23 & \textbf{17.2} & \textbf{41.3} & \textbf{98.2} & \textbf{2.75} &  \textbf{1.1} & \textbf{40.3} & 97.9 & 5.18 &  1.4 \\
\bottomrule
\end{tabular}
\end{table*}

\paragraph{TTFT attainment.}
Averaged across offered rates, \sys{} achieves $43.1$, $39.2$,
$41.3$, and $40.3\%$ on workloads A--D, respectively, compared with
$38.1$, $27.2$, $37.8$, and $32.8\%$ for the respective best baselines.
These correspond to gains of $3.5$--$12.0$ percentage points
($9$--$44\%$ relative).
The advantage is more pronounced under high load: at $7.0\reqs$
on workload A, \sys{} attains $40.0\%$, compared with $29.6\%$
for \edfp{} and $6.8\%$ for \fcfs{}.

\paragraph{E2E attainment and goodput.}
\sys{} leads on workloads A
($99.8\%$, $5.49\reqs$) and C ($98.2\%$, $2.75\reqs$).
On B, \sys{} leads through $1.5\reqs$, whereas \sjf{} leads at
higher rates. Averaged across all rates on B, \sjf{} exceeds
\sys{} by $1.0$ percentage point in E2E attainment
($86.1$ vs.\ $85.1\%$), with goodput of $1.28$ vs.\ $1.23\reqs$.
On D, \edfp{} achieves $99.4\%$ attainment compared with $97.9\%$
for \sys{}. However, \sys{} improves TTFT attainment over these
E2E-leading policies by $12.0$ and $8.5$ percentage points on B
and D, respectively. \sys{} matches or exceeds
\fcfs{} in E2E attainment and falls below \edf{} only at the two
highest rates on B.

\paragraph{Violation time.}
Violation time further distinguishes policies with similar SLO
attainment. On A, \sys{} maintains zero p99 E2E violation time, 
whereas \sjf{} and \fcfs{} reach $152.3\,$s and
$70.4\,$s, respectively, at $7.0\reqs$.
On C, \sys{} remains below $6.5\,$s, while
\sjf{} reaches $116.9\,$s at $3.2\reqs$.
Despite not leading in E2E attainment on B, \sys{} achieves the
lowest p99 violation time, averaging $17.2\,$s
across rates compared with $27.1\,$s for the best baseline and
$73.9\,$s for \sjf{}.
On D, \edfp{} leads with zero p99 violation time, followed by
\sys{} ($1.4\,$s), \sjfp{} ($8.3\,$s), and \sjf{} ($13.8\,$s).

\paragraph{Per-service queueing delay.}
On workload D, \sys{} yields p99 queueing delays of $66.6$, $30.5$,
and $7.4\,$s for chat-basic, chat-premium, and news-batch, respectively,
whose median E2E budgets are $75.7$, $42.8$, and $11.6\,$s.
In contrast, news-batch incurs $30.8\,$s of p99 queueing delay under
\sjf{}, despite having the tightest E2E budget.
For this class, \sys{} reduces p99 E2E violation time from $22.0$
to $2.3\,$s compared with \sjf{}.
It also improves E2E attainment from $92.0\%$ to $97.2\%$ and
TTFT attainment from $48.7\%$ to $68.6\%$.

\paragraph{Cost of guarded preemption.}
\label{sec:eval-tradeoffs}
Deadline rescue preempts fewer victims per run than unguarded
rank-inversion preemption: $549$ vs.\ $873$ on A, $104$ vs.\ $291$
on B, $283$ vs.\ $563$ on C, and $688$ vs.\ $1257$ on D.
Nearly all \sys{} victims pass the feasibility check rather than
being already overdue ($549.1$ of $549.2$ on A).
On B, \edfp{} recomputes $564$K victim tokens per run and achieves
$71.9\%$ E2E attainment and $1.01\reqs$ goodput, both below
\fcfs{} ($78.4\%$ and $1.14\reqs$).
In contrast, \sys{} recomputes $207$K tokens per run while achieving
$85.1\%$ E2E attainment.
Mean per-step scheduling overhead remains within $0.13\msunit$
of \fcfs{} across all workloads.

\subsection{Sensitivity Analysis}
\label{sec:eval-sensitivity}

\begin{figure*}[t]
\centering
\includegraphics[width=\textwidth]{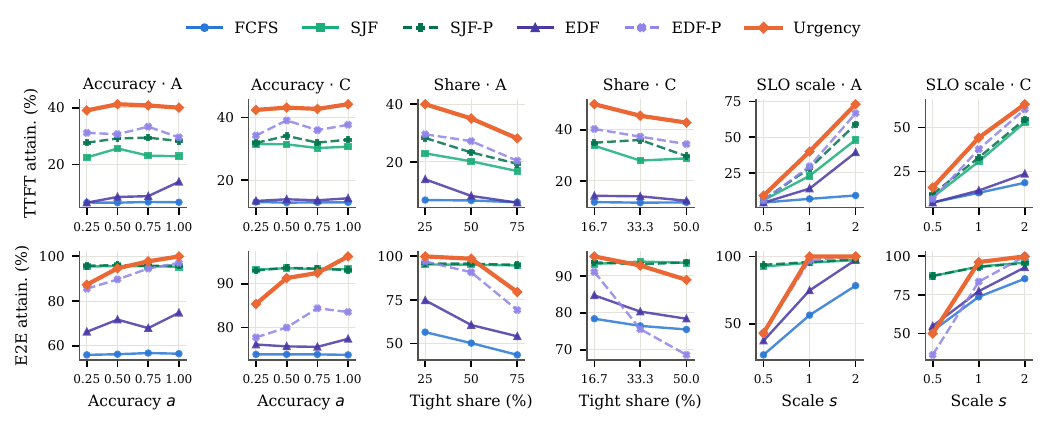}
\caption{TTFT and E2E attainment sensitivity on A ($7.0\reqs$)
  and C ($3.1\reqs$).}
\Description{A two-row, six-column grid of line plots with six policy
lines per panel. The first two columns sweep estimate accuracy: the
Urgency line is highest and almost flat in the top row, and falls from
highest toward the SJF lines in the bottom row as accuracy degrades. The
middle two columns sweep the tight class's share: Urgency stays highest
in the top row while its bottom-row line declines below SJF at large
tight shares. The last two columns sweep the SLO scale: all lines rise
with the scale, Urgency on top throughout the top row, while in the
bottom row the SJF lines are far above Urgency at scale one half.}
\label{fig:eval-sens}
\end{figure*}

We evaluate sensitivity to output-length accuracy, service composition,
SLO scaling, and policy parameters on workload A at $7.0\reqs$ 
and workload C at $3.1\reqs$.
Each study varies one factor while holding request content and arrival
times fixed.
Figure~\ref{fig:eval-sens} presents the first three studies;
Table~\ref{tab:eval-knobs} summarizes policy-parameter sensitivity.

\paragraph{Output-length accuracy.}
We set $\Lhat=L(1+e)$, with $e$ drawn uniformly from
$[-(1-a),1-a]$ and $a \in \{1.0, 0.75, 0.5, 0.25\}$, yielding
mean absolute relative errors of $0$--$37.5\%$.
All policies receive the same per-request errors, while SLO outcomes
are evaluated using true output lengths.
Across the sweep, \sys{} maintains the highest TTFT attainment among
all six policies, ranging from $39.1$ to $41.2\%$ on A and from
$42.4$ to $44.2\%$ on C, even with errors up to $\pm75\%$.
The TTFT deadline and TTFT-slack score do not directly depend on
$\Lhat$ (Eqs.~\eqref{eq:ddl-ttft} and~\eqref{eq:tau-pre}).

In contrast, the E2E deadline, fallback score, and victim-feasibility
check depend on $\Lhat$.
As accuracy decreases, \sys{}'s E2E attainment declines from
$99.9$ to $87.3\%$ on A and from $96.2$ to $85.4\%$ on C.
At $a=0.75$ ($\pm25\%$ error), \sys{} still leads on A and remains
within one percentage point of \sjf{} on C.
At $a \leq 0.5$, \sjf{} and \sjfp{} lead, with nearly constant E2E
attainment across the sweep.
Although \sys{}'s p99 E2E violation time increases from $0$ to
$54.9\,$s on A, it remains the lowest among all six policies at
every accuracy on both workloads.

\paragraph{Service composition.}
We vary the tight class from a minority to a majority of requests.
Chat-premium contributes $25/50/75\%$ of A. In C, it contributes
$17/33/50\%$, while summarize-batch remains fixed at one third. \sys{}
has the highest TTFT attainment at every share: $+10.4$, $+7.9$, and
$+7.8$ points over the best baseline on A, and $+8$ to $+10$ points on
C. On A, its premium-class TTFT attainment varies by only ${\sim}3$
points, indicating that most of the aggregate decline comes from the
larger weight of this harder class.

E2E attainment decreases as the share of deferrable requests shrinks.
On A, \sys{} remains at ${\geq}98.6\%$ through equal shares, then falls
to $79.5\%$ when the tight class reaches $75\%$, below the \sjf{} pair
at ${\sim}95\%$. On C, \sys{} falls below \sjf{} when the tight class
reaches one third. The p99 E2E violation time remains lowest on A at
every share: at the $75\%$ point, it is $34.6\,$s, compared with
$43.8\,$s for the next-best policy. On C, \sys{} is lowest or
second-lowest at $11$--$12\,$s, while \edfp{} increases from $9.2$ to
$30.9\,$s.

\paragraph{SLO scale.}
We scale both class parameters $M$ and $\Theta$ by
$s \in \{0.5, 1, 2\}$, proportionally scaling TTFT and E2E budgets
while preserving their ratios across services.
Requests and arrival times remain fixed.
\sys{} achieves the highest TTFT attainment at all three scales
on both workloads. On A, attainment increases from $9.1\%$ at
$s{=}0.5$, where no baseline exceeds $6.1\%$, to $73.2\%$ at
$s{=}2$.

At $s{=}2$, \sys{} achieves $100$ and $99.9\%$ E2E attainment
on A and C, respectively, with zero p99 E2E violation time.
At $s{=}0.5$, median E2E budgets on C are $12$--$38\,$s,
and size-ordered policies lead: $93.8\%$ vs.\ $43.1\%$ for
\sys{} on A, and $87.3$ vs.\ $50.0\%$ on C.
\sys{} also no longer achieves the lowest p99 E2E violation time.
These results suggest that its E2E gains depend on sufficient slack
to defer requests, whereas its TTFT advantage persists under tighter
SLOs. The policy parameters $A$, $\varepsilon$, and $\delta$
remain fixed in seconds, so this sweep also changes their magnitudes
relative to the SLO budgets.

\begin{table}[t]
\centering
\small
\setlength{\tabcolsep}{4.5pt}
\caption{Sensitivity to \sys{} parameters on C at $3.1\reqs$.}
\label{tab:eval-knobs}
\begin{tabularx}{\linewidth}{@{}>{\raggedright\arraybackslash}Xrrrr@{}}
\toprule
Variant & TTFT (\%) & E2E (\%) & Viol.\ p99 (s) & Victims \\
\midrule
default & 44.2 & 96.2 &  2.8 & 374 \\
rescue off & 34.0 & 96.5 &  2.4 &   0 \\
$\varepsilon = 0.1\,$s & 41.5 & 99.2 &  0.0 & 227 \\
$\delta = 30\,$s & 42.3 & 98.8 &  0.0 & 245 \\
$\delta = 60\,$s & 38.3 & 97.0 & 10.2 & 139 \\
$A = 0\,$s   & 41.8 & 96.7 &  1.6 & 362 \\
$A = 120\,$s & 44.0 & 98.1 &  1.4 & 356 \\
\bottomrule
\end{tabularx}
\end{table}

\paragraph{Policy parameters.}
We vary one parameter at a time: the aging window
$A \in \{0, 2, 10, 30, 120, 10^5\}\,$s, preemption trigger band
$\varepsilon$ from $0.1$ to $2.0\,$s, victim guard $\delta$ from
$1$ to $60\,$s, and whether rescue is enabled.
The largest $\varepsilon$ exceeds every TTFT budget, satisfying
the trigger condition for all otherwise eligible requests.
Table~\ref{tab:eval-knobs} reports results for C, as A maintains
${\geq}99.6\%$ E2E attainment and zero p99 E2E violation time
across all variants.

Disabling rescue reduces TTFT attainment by $4.9$ and $10.2$
percentage points on A and C, respectively, while changing E2E
attainment by less than half a percentage point.
On C, reducing $\varepsilon$ to $0.1\,$s lowers TTFT attainment
by $2.7$ percentage points but raises E2E attainment to $99.2\%$,
with zero p99 violation time.
Increasing $\varepsilon$ to $2.0\,$s lowers E2E attainment to
$90.4\%$ and raises p99 violation time to $8.1\,$s.

Increasing $\delta$ to $30\,$s reduces p99 violation time from
$2.8$ to $0.03\,$s at a cost of $1.9$ percentage points in TTFT
attainment. At $\delta=60\,$s, the policy rejects $416$ rescue
plans per run and loses $5.9$ TTFT percentage points.
With the default $\delta=1\,$s, no plans are rejected, and the
minimum observed post-preemption victim slack is $3.5\,$s.

Varying $A$ from $0$ to $120\,$s changes aggregate attainment
by only a few percentage points, with no monotonic trend.
In a separate stress case, effectively disabling promotion
($A=10^5\,$s) and disabling rescue increases C's p99 E2E violation
time from $2.4$ to $75.6\,$s.

\section{Related Work}
\label{sec:related}

\paragraph{SLO-aware LLM serving.}
FastServe uses preemptive multi-level feedback queues~\cite{wu2023fast}, QLM reorders queues for
E2E SLOs~\cite{patke2024queue}, Chameleon uses non-preemptive
multi-queues~\cite{iliakopoulou2025chameleon}, and JITServe,
closest to our objective, optimizes heterogeneous SLO goodput under imprecise lengths~\cite{zhang2026jitserve}.
Other approaches use token allocation~\cite{chen2025slos}, speculative
decoding~\cite{li2026adaserve}, agent scheduling~\cite{luo2025autellix},
or autotuning~\cite{cheng2025scoot}. \sys{} unifies admission and
overdue-request handling through one slack score over calibrated
per-request deadlines, with preemption guarded by victims' predicted E2E feasibility rather than FastServe's
priority-driven demotion.

\paragraph{Classical policies and scheduling theory.}
EDF's optimality under known execution times~\cite{liu1973scheduling} and
\sjf{}'s for mean waiting~\cite{schrage1968proof} are classical.
LLM queueing analyses show size- and arrival-based heuristics can be
arbitrarily suboptimal under heterogeneous prefill and decode
lengths~\cite{wang2025llm,dai2025throughput,ao2025optimizing}.
\sys{} specializes laxity scheduling by predicting execution time from
live co-batched state.

\paragraph{Prediction for LLM serving.}
Prior work uses stable per-query cost profiles~\cite{crankshaw2017clipper}
or offline phase profiling for budgets or
placement~\cite{agrawal2024taming,zhong2024distserve}; Cannikin estimates
deadlines for concurrent LoRA services~\cite{zhu2025cannikin}.
\sys{} instead predicts per-request execution time online from scheduler
state, with accuracy measured against an oracle.
Orthogonal output-length approaches include learned
predictors~\cite{jin2023s,qiu2024power}, LLM
self-perception~\cite{zheng2023response}, and scheduling under imprecise
estimates~\cite{zhang2026jitserve}.

\section{Conclusion}
\label{sec:conclusion}

We present \sys{}, a slack-based scheduler for heterogeneous TTFT
and E2E SLOs, combining bounded aging with E2E-aware proactive
preemption. Its lightweight closed-form predictor estimates remaining
execution time with at most $9\%$ median error.
Its vLLM implementation improves TTFT attainment averaged across offered
rates by up to $12$ percentage points over each workload's best baseline
and reduces mean per-rate p99 E2E violation time by $76.6$--$100\%$
relative to \sjf{} and \sjfp{}.

\bibliographystyle{mlsys2025}
\bibliography{refs}

\clearpage
\mlsystitlerunning{Urgency: Supplementary Appendix}
\twocolumn[
\let\nohyperref\relax
\mlsystitle{\sys: Slack-Based Request Scheduling for LLM Serving
  with Heterogeneous Latency SLOs\texorpdfstring{\\}{: }Supplementary Appendix}
\vskip 0.3in
]
\thispagestyle{plain}
\appendix
\setcounter{table}{0}
\setcounter{figure}{0}
\renewcommand{\theHtable}{\Alph{section}.\arabic{table}}
\renewcommand{\theHfigure}{\Alph{section}.\arabic{figure}}
\renewcommand{\thetable}{\Alph{section}\arabic{table}}
\renewcommand{\thefigure}{\Alph{section}\arabic{figure}}
\section{Prediction Measurements and Model Comparisons}
\label{sec:prediction-appendix}

\subsection{Profiling Setup}
\label{sec:pred-setup-detail}

The evidence comes from an offline profiling campaign on the vLLM
engine: two models (Llama-2-7B/13B, one A100-40GB) $\times$ four
chunked-prefill configurations (disabled; cap $K{=}256$; $K{=}512$; no
cap) $\times$ three offered-load levels calibrated to $0.3/0.6/0.9$ of
each model's saturation throughput. Within each model, every run
replays the same ShareGPT~\cite{sharegpt2023} requests on one Poisson
arrival sequence, time-scaled to the target rate, so the
(configuration, load) cells differ only in the knob under study; a
per-step tracer records each step's token composition and timing (1.3M
steps, ${\sim}50$K requests). Per-request analyses use finished,
never-preempted requests.

\begin{table}[ht]
\centering
\small
\caption{Predictor notation, extending Table~\ref{tab:notation}.}
\label{tab:prednotation}
\begin{tabularx}{\linewidth}{@{}l>{\raggedright\arraybackslash}X@{}}
\toprule
$\mathrm{pf}$, $\mathrm{dc}$ & prefill / decode tokens scheduled in one
  engine step \\
$\gzero$; $\gpre$, $\gdec$ & step-time coefficients: per-step floor;
  per-token costs \\
$\hat{t}(\mathrm{pf}, \mathrm{dc})$ & modeled step time,
  Eq.~\eqref{eq:steptime} \\
prefill span & first prefill step to first token (\S\ref{sec:pred-prefill}) \\
$F_0$ & prefill tokens other requests contribute to $r$'s first step \\
\bottomrule
\end{tabularx}
\end{table}

\subsection{Step-Time Model Comparison}

Figure~\ref{fig:steptime} plots traced 7B steps against total token
load. Step time stays near a $\sim12\msunit$ floor up to
$\sim100$--$200$ tokens and then grows approximately linearly; 13B
shows the same pattern with a $\sim22\msunit$ floor. Running requests
peak at $101$ of $256$ sequence slots, and mean step token load is
about $1\%$ of the budget, so these capacity limits do not bind in the
measured regime.

Prior work models a batch of $b'$ tokens with the piecewise-linear law
$t_{b'}=c+a\cdot\max(0,b'-b_0)$~\cite{dai2025throughput}. Fitting our
traces yields $b_0=0$ for both models, leaving the intercept to capture
the floor. Total tokens alone, however, miss the cost difference
between prefill and decode. The non-monotonic median near $10^2$
tokens marks a transition from decode-dominated to prefill-dominated
steps. Table~\ref{tab:stepmodels} compares the fits and reports the
adopted coefficients. For 7B, a decode token costs about $3.5\times$
a prefill token, consistent with attending over accumulated KV context
rather than amortizing computation across many tokens.

\begin{table}[t]
\centering
\small
\caption{Candidate step-time model accuracy
(cf.~\cite{dai2025throughput}); MdAPE is median absolute percentage error.}
\label{tab:stepmodels}
\setlength{\tabcolsep}{5.5pt}
\resizebox{\linewidth}{!}{%
\begin{tabular}{@{}llrrr@{}}
\toprule
Model & Step-time model & $R^2$ & MAE (ms) & MdAPE \\
\midrule
7B  & $\alpha_0 + \alpha_1 \cdot \text{total}$ & $0.910$ & $2.20$ & $11.9\%$ \\
    & $\gzero + \gpre\,\mathrm{pf} + \gdec\,\mathrm{dc}$ & $0.976$ & $1.08$ & $5.4\%$ \\
13B & $\alpha_0 + \alpha_1 \cdot \text{total}$ & $0.959$ & $1.74$ & $6.4\%$ \\
    & $\gzero + \gpre\,\mathrm{pf} + \gdec\,\mathrm{dc}$ & $0.976$ & $1.17$ & $3.8\%$ \\
\midrule
\multicolumn{5}{@{}l}{Adopted: 7B\ $\gzero{=}11.95\msunit$,
$\gpre{=}74.7\usunit$/tok, $\gdec{=}260.8\usunit$/tok;} \\
\multicolumn{5}{@{}l}{13B\ $\gzero{=}22.07\msunit$, $\gpre{=}137.6\usunit$/tok,
$\gdec{=}405.3\usunit$/tok.} \\
\bottomrule
\end{tabular}}
\end{table}

Each least-squares fit pools all traced steps across configurations
and loads, without request-level execution times. Binned medians at
each offered load follow the same curve: load changes step composition
while the composition-to-time relationship remains similar.

\subsection{Prefill Model Comparison}

\begin{figure}[t]
  \centering
  \includegraphics[width=\columnwidth]{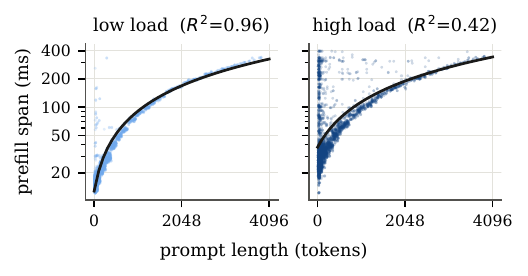}
  \caption{Prefill span and M-P fits by prompt length under
  whole-prompt configurations (Llama-2-7B).}
  \label{fig:spancollapse}
\end{figure}

Fitting prefill span on prompt length separately for each
(configuration, load) cell works at low and medium load
($R^2=0.86$--$0.99$), but degrades at high load with whole prompts
($R^2=0.41$--$0.55$; Figure~\ref{fig:spancollapse}). The additive cost
comes from one decode token per decode-phase request currently in the
running queue ($\ndec$ requests) and other requests' prefill tokens ($F_0$). In whole-prompt configurations, $F_0$ comprises
prompts admitted alongside the target. Total token load explains nearly
all short-prompt span variation ($R^2\geq0.99$); sequence and token
caps do not bind and preemption is rare. Unlike $\ndec$, $F_0$ is known
only after the admission decisions that prediction must inform.

\begin{table}[t]
\centering
\small
\caption{Prefill-span MdAPE ranges over 18 (model, configuration,
load) cells. M-I reports p10--p90 width relative to the median span.}
\label{tab:spanmodels}
\setlength{\tabcolsep}{3.4pt}
\begin{tabular}{@{}llll@{}}
\toprule
Span model & Decision-time inputs & Span fit & MdAPE \\
\midrule
M-P & $P$ + load label & per cell & $8.0$--$44.7\%$ \\
M-L & $P$, $\ndec$, $F_0$ & pooled & $5.2$--$38.8\%$ \\
\rowcolor{green!10}
\textbf{M-S (final)} & $P$, $K$, $\ndec$ & none & $6.5$--$9.0\%$ \\
M-O (oracle) & realized compositions & none & $4.8$--$8.9\%$ \\
M-I (interval) & cell identity & lookup & width $0.5$--$1.3\times$ \\
\bottomrule
\end{tabular}
\end{table}

Table~\ref{tab:spanmodels} compares five models on the same request
pool. M-P fits prompt length per cell and would require a current-load
label. M-L pools a regression on $(P,\ndec,F_0)$. The selected M-S
sums modeled step costs (Eq.~\eqref{eq:prefill}); M-O uses each step's
realized composition as an oracle; M-I looks up empirical per-cell
span percentiles. M-S needs no span-level fit and costs $O(1)$.

M-P reaches $44.7\%$ error at high load. M-L reaches $38.8\%$ at
chunk-256 low load despite realized co-admission, because its regression
mishandles the chunked staircase. Without chunking, costing the single
step as $\gzero+\gpre(P+F_0)+\gdec\,\ndec$ using realized $F_0$
yields $R^2\geq0.99$. This refinement depends on admission outcomes
and is validated only without chunking, so it is excluded at decision time.

\subsection{Decode Validation}
\label{sec:pred-decode-detail}

\begin{figure}[t]
  \centering
  \includegraphics[width=\columnwidth]{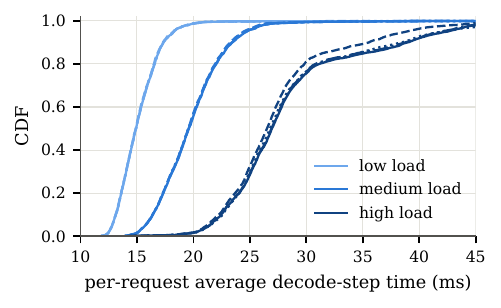}
  \caption{CDFs of per-request average decode-step time by chunking
  configuration and offered load (Llama-2-7B).}
  \label{fig:decodecdf}
\end{figure}

Figure~\ref{fig:decodecdf} shows that per-request average decode-step
time is narrowly distributed at a fixed arrival rate (7B high load:
p50 $26.8$, p90 $37.9\msunit$). It is nearly independent of output
length ($|\mathrm{corr}|\leq0.03$) and chunking configuration; the four
curves within each load bundle nearly coincide. Regressing total
decode time on output length recovers the measured average step time
to within $1\%$.

The concurrency-based estimate $\gzero+\gdec\,d$ gives
$14.2/17.7/24.1\msunit$ against measured average decode-step times of
$15.2/19.8/28.2\msunit$. Its $6$--$15\%$ shortfall grows with load
because it omits co-batched prefills; adding each request's realized
prefill contribution closes the mean gap to under $1\%$. The linear
concurrency term reflects the roughly constant per-token cost of
streaming KV context above the fixed step floor. At realized decode
load, Eq.~\eqref{eq:decode} has $5$--$9\%$ median error across the
three rates. Using pass-time concurrency for that future average is
an explicit extrapolation (\S\ref{sec:pred-decode}).

\end{document}